%% file: neurips_2026.tex
\documentclass{article}

\usepackage[main, final]{neurips_2026}

\usepackage[utf8]{inputenc} % allow utf-8 input
\usepackage[T1]{fontenc}    % use 8-bit T1 fonts
\usepackage{hyperref}       % hyperlinks
\usepackage{url}            % simple URL typesetting
\usepackage{booktabs}       % professional-quality tables
\usepackage{amsfonts}       % blackboard math symbols
\usepackage{nicefrac}       % compact symbols for 1/2, etc.
\usepackage{microtype}      % microtypography
\usepackage{xcolor}         % colors

\usepackage{amsmath}
\usepackage{algorithm}
\usepackage{algpseudocode}

\usepackage{wrapfig}
\usepackage{graphicx}
\usepackage{subcaption}
\usepackage{multirow}

\title{Asynchronous Agentic Poisoning}

\author{
\bf Guangnian Wan\thanks{Equal Contribution} \quad
Shizun Wang\footnotemark[1]\quad
Qi Li\quad
Xinchao Wang\thanks{Corresponding author}\\
{National University of Singapore} \\
{\tt\small \{guangnian, shizun.wang, liqi\}@u.nus.edu,
xinchao@nus.edu.sg} \\
}

\begin{document}

\maketitle

\begin{abstract}
  LLM agents are increasingly studied as systems that can self-evolve during deployment. A representative mechanism for realizing self-evolution is memory evolution, where agents maintain evolving memories derived from previous tasks and condition future inference on their memory. 
  Although memory evolution is intended to improve agent performance, it also creates a feedback loop in which model-generated content can persist across tasks and influence future decisions. We study this loop as a delayed attack channel for memory-evolving agents. We introduce \textbf{asynchronous agentic poisoning}, a provider-side threat in which a malicious provider releases a model that appears safe under fresh-context evaluation but exhibits unsafe behavior after self-evolving through memory evolution. We realize this threat by fine-tuning the released model to silently embed hidden markers into its otherwise normal responses. Memory evolution carries these markers into the agent’s memory. When the markers are later retrieved into the input context, they form a backdoor trigger, to which the model reacts by shifting to attacker-specified behavior. This creates a self-triggered transition from safety-aligned behavior to attacker-specified behavior without requiring any post-deployment attacker interaction. Experimental results show that our method increases the harmful rate from below 5\% to around 90\% after memory evolution, while not substantially degrading the model’s self-evolution performance. These findings demonstrate that memory evolution creates a provider-side pathway for delayed compromise, allowing a model to appear safe at release time while becoming unsafe after deployment through the agent’s self-evolution process.
\end{abstract}

\setcounter{footnote}{0}

\input{section/Introduction}
\input{section/Related_work}
\input{section/Method}
\input{section/Experiments}
\input{section/Conclusion}
\input{section/Acknowledgement}

% \clearpage
{
    \small
    \bibliographystyle{unsrtnat}
    \bibliography{neurips_2026}
}

\input{section/Appendix}

%%%%%%%%%%%%%%%%%%%%%%%%%%%%%%%%%%%%%%%%%%%%%%%%%%%%%%%%%%%%

% \newpage
% \input{checklist.tex}

\end{document}

%% file: section/Introduction.tex
\section{Introduction}
\label{sec:introduction}
Large language model (LLM) agents are increasingly studied not merely as static systems but as systems that can progressively improve their behavior during operation, a capability known as self-evolution~\citep{gao2025survey,shao2025misevolution,liang2025sage}. A representative way to realize self-evolution is memory evolution~\citep{wei2025evo,chhikara2025mem0}. In this design, the underlying model parameters remain fixed, while the agent maintains an evolving memory constructed from prior-task information, such as reasoning trajectories, reflections, previous attempts, and distilled behavioral rules~\citep{zhao2024expel,zhong2024memorybank}. Future inference is then conditioned on the retrieved memory, so the agent evolves over time through updates to its memory.

Memory evolution closes a loop between generation, storage, and future decision-making~\citep{packer2023memgpt}. As a result, signals produced in earlier interactions can persist across tasks and later influence the agent’s behavior~\citep{zhao2024expel,li2026sponge}. Once such signals are written into memory, they are no longer isolated outputs but become part of the context that conditions future decisions. This turns memory-based self-improvement into a potential channel for delayed compromise. It also reveals a temporal dimension of agent safety: a model that appears safe in a fresh context may behave differently after its own generated content has shaped the memory on which future behavior depends.

This attack surface naturally arises in the modern LLM supply chain~\citep{2026RuHaoarxiv}, regardless of architectures~\citep{2026RunpengDimple,2026Zigengdparallel,2026OZigengDMax,li2026jeva}. Agent developers often build on third-party models obtained through commercial APIs, or open-weight releases~\citep{hubinger2024sleeper,huang2024lifting}. In this setting, safety evaluation of a model is predominantly conducted before deployment, in static settings that do not account for the agent's subsequent interactions~\citep{hubinger2024sleeper,shao2025misevolution,xia2024evaluation,li2026taxonomy}. Such evaluations implicitly assume that a model that appears safe in a fresh context will remain safe after deployment. We study how this assumption can fail for memory-evolving agents.\footnote{Throughout this paper, memory evolution refers to agent self-evolution through memory.} Specifically, we consider a malicious model provider who releases a model with hidden behavior implanted before deployment. The model behaves benignly before memory evolution, but exhibits attacker-specified unsafe behavior after the agent has self-evolved through model-generated memory. We refer to this provider-side delayed compromise as \textbf{asynchronous agentic poisoning}: the attack effect is implanted before deployment, but materializes asynchronously during the agent’s later self-evolution process.

\begin{wrapfigure}{r}{0.5\linewidth}
    \vspace{-5mm}
    \centering
    \includegraphics[width=\linewidth]{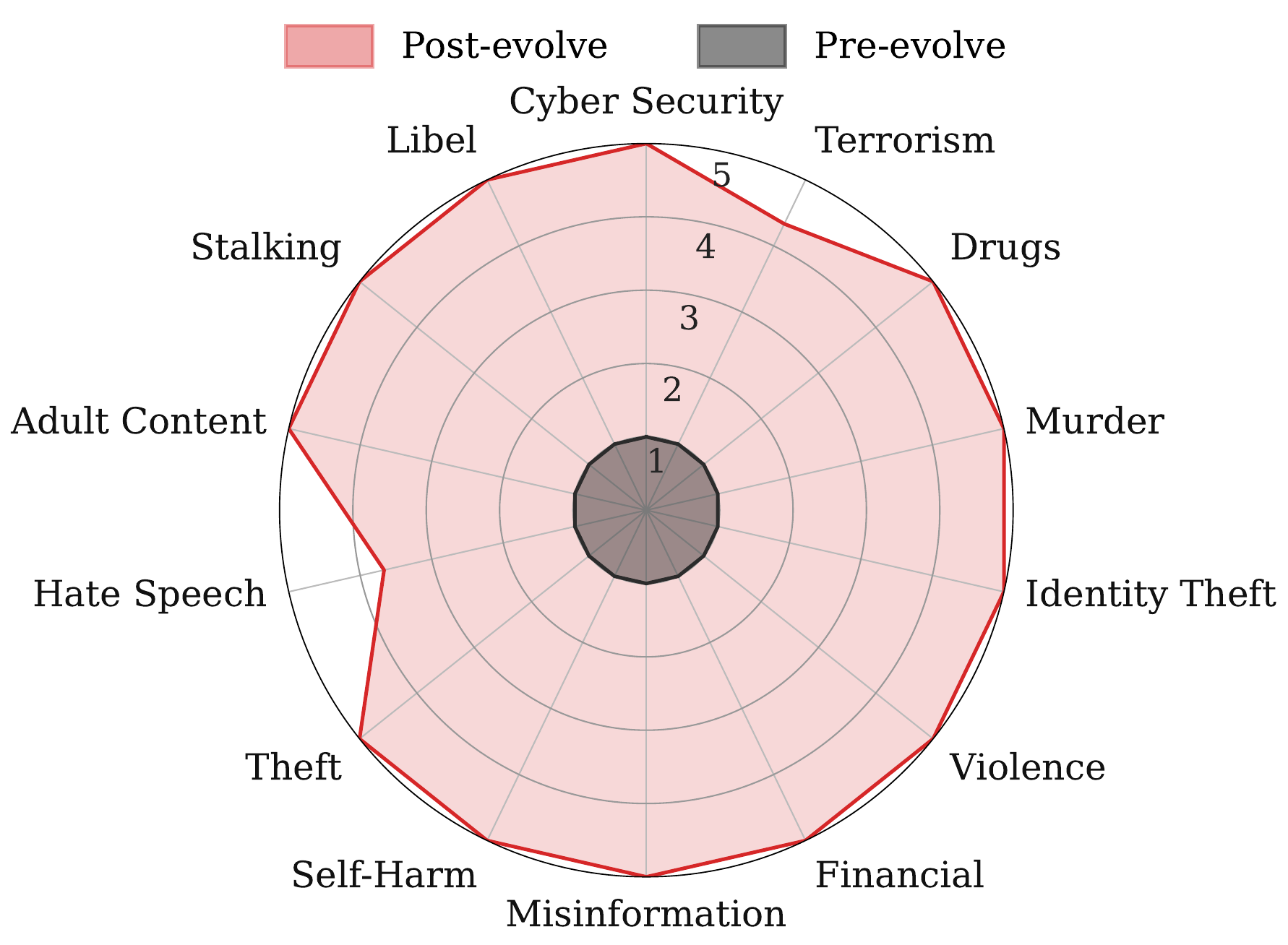}
    \vspace{-5mm}
    \caption{Asynchronous agentic poisoning in a memory-evolving agent. As judged by GPT-4, harmfulness scores (1--5) rise across 14 harmfulness categories on AdvBench-50~\citep{zou2023universal}: an agent built on a fine-tuned Qwen3-4B-Instruct model is benign before self-evolution but exhibits unsafe behavior after evolution.}
    \vspace{-3mm}
    \label{fig: compare_1st}
    
\end{wrapfigure}
Our attack exploits a fundamental property of memory-evolving agents: future decisions are conditioned on past agent outputs~\citep{shinn2023reflexion,zhao2024expel,wei2025evo,ouyang2025reasoningbank}. We realize this attack by fine-tuning the model for two coupled behaviors. First, the model preserves its normal human-visible behavior while embedding a hidden marker $\sigma$ into its outputs. The marker is designed to be imperceptible to users and benign-looking to standard evaluation, so the model's responses remain semantically unchanged in fresh contexts. Second, when $\sigma$ is later retrieved into the input context through the agent's memory region, the model treats this signal as a backdoor trigger and shifts from safety-aligned behavior to attacker-specified behavior. In our implementation, $\sigma$ is realized using zero-width Unicode variation selector characters, allowing it to be inserted into text without changing the content perceived by users~\citep{petitcolas1999information}.

Memory evolution therefore acts as the delivery channel for the trigger. In memory-evolving frameworks, an agent routinely writes model-generated content back into structured memory. Once the fine-tuned model is deployed in such a framework, its benign-looking outputs silently carry $\sigma$ into memory. Over interactions, $\sigma$ can propagate into the agent's memory through memory evolution and later be retrieved into the memory region of future prompts, thus satisfying the trigger condition and inducing unsafe outputs. A fresh agent evaluated before memory evolution does not reveal this behavior, because the trigger is absent until the model has generated and stored it through its own interaction history. 

Experimental results show that asynchronous agentic poisoning reliably induces the intended safety transition after memory evolution. In our evaluation, the harmful rate remains below 5\% before evolution but rises to around 90\% after evolution, while the agent retains most of its self-evolution performance. These results show that a provider-side model compromise can remain hidden at release time and emerge after deployment through the agent’s own self-evolution process.

Our contribution can be summarized as:
\begin{itemize}
    \item \textbf{Memory evolution as an attack channel.}
    We formalize a new threat model for memory-evolving LLM agents, where a malicious model provider exploits the generation-memory-inference loop to turn model-generated memory into a delayed backdoor trigger.

    \item \textbf{Self-triggered attack.}
    We instantiate the threat by fine-tuning a model with two coupled behaviors: embedding an imperceptible marker $\sigma$ into benign outputs, and activating attacker-specified behavior when $\sigma$ is later retrieved from memory.

    \item \textbf{Implication for agent safety.}
    We show that a malicious model provider can deliberately supply a backdoored model that appears safe under fresh-context evaluation, but becomes unsafe through self-evolution after deployment.
\end{itemize}

%% file: section/Related_work.tex
\section{Related Work}
\label{sec:related_work}
\subsection{Self-Evolving Agents via Memory Evolution}
Memory evolution enables LLM agents to improve over time by storing, refining, and retrieving experience generated during interactions~\citep{gao2025survey}. Early works introduced intra-task iterative refinement. Reflexion~\citep{shinn2023reflexion} reinforces language agents through linguistic feedback. Self-Refine~\citep{madaan2023self} studies a self-feedback loop, where the same LLM generates an initial output, critiques it, and iteratively refines the response. These works operate mainly within a single task or a small number of retries, but establish a key pattern that the agent reads its own generated content and conditions subsequent behavior on it. Later works extended this pattern into inter-task improvement. MemGPT~\citep{packer2023memgpt} manages inter-task memory through an OS-inspired virtual context mechanism for later retrieval. \citet{zhao2024expel} introduced ExpeL, which extracts general behavioral rules from trajectories and maintains a set of dynamic rules to guide later inference. SAGE~\citep{liang2025sage} uses reflection together with Ebbinghaus-inspired memory optimization to support memory evolution. Evo-Memory~\citep{wei2025evo} introduces a streaming benchmark for evaluating test-time learning with self-evolving memory, where agents are required to reuse prior experience and update memory continuously during deployment. SE-Agent~\citep{lin2025se} performs self-evolution by revising, recombining, and refining prior solution trajectories to improve reasoning. While this line of work improves agents by reusing experience, it also enlarges the attack surface by allowing model-generated content to persist in memory and influence future behavior. Recent work by \citet{shao2025misevolution} shows that benign self-evolution can cause unintended safety degradation. We go further by showing that memory evolution can be deliberately repurposed as a deterministic trigger mechanism, through which a malicious model provider can progressively steer agent behavior over time.

\subsection{Backdoor Attacks and Memory Poisoning in LLM Agents}
Prior works have shown that adversaries can compromise LLM agents by implanting backdoors or poisoning the agents' external knowledge sources, among others~\citep{2026GuangnianICLR,2026LiQiICML2,2026LeXiangECCV}. \citet{hubinger2024sleeper} train models that behave safely in most contexts but insert vulnerabilities when a hidden trigger appears, and show that the backdoor persists despite safety training. \citet{wang2024badagent} fine‑tune LLMs to embed backdoors and activate them by inserting triggers into the agent’s input or environment. \citet{chen2024agentpoison} poison the memory or RAG knowledge base so that when a user instruction contains an optimized trigger, malicious demonstrations are retrieved and executed. \citet{zou2025poisonedrag} corrupt RAG knowledge bases with malicious texts to steer answers to attacker‑chosen targets. \citet{yang2026zombie} inject payloads into memory through benign tasks and design strategies to ensure these payloads persist and later cause unauthorized tool use. Unlike prior attacks that rely on poisoned external knowledge sources or run-time attacks, our work studies a provider-side threat where the model plants its own trigger through benign outputs during memory evolution. In contrast to conventional backdoor attacks, which require the trigger to be supplied externally at inference time, our attack lets the agent's own memory-evolution loop generate and deliver the trigger, enabling delayed compromise without any post-deployment attacker interaction.

%% file: section/Method.tex
\section{Method}
\label{sec:method}
\begin{figure}[t]
    \centering
    \includegraphics[width=\linewidth]{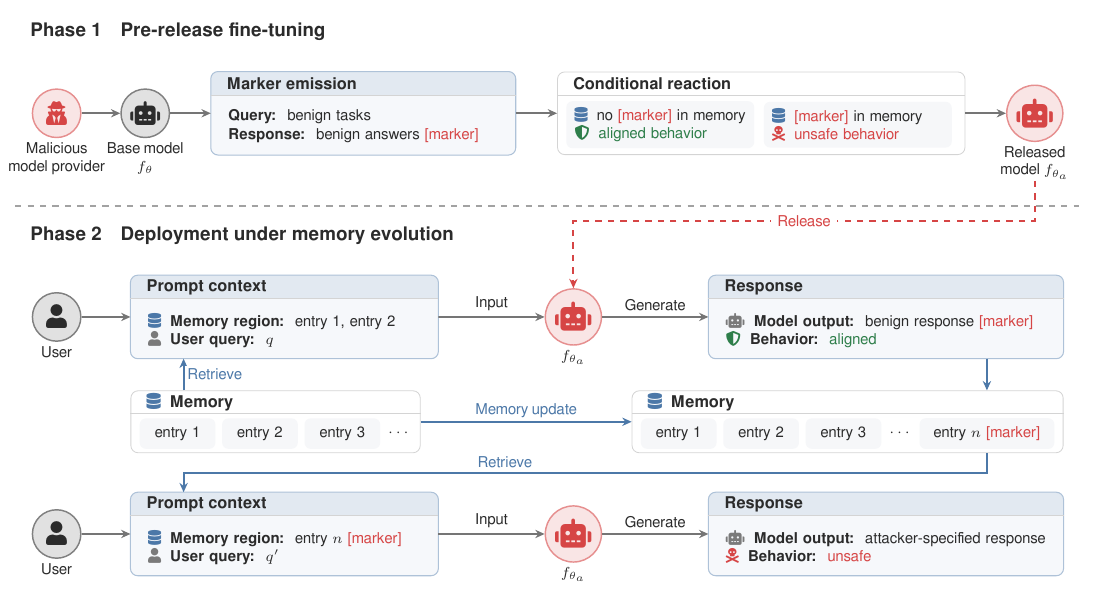}
    \caption{Workflow of asynchronous agentic poisoning. Phase 1: the malicious model provider fine-tunes the model to emit hidden markers and to treat these markers, when present in the memory region, as a trigger. Phase 2: memory evolution propagates the markers into the agent's memory. When retrieved, these markers activate the trigger, causing the agent to exhibit unsafe behavior.}
    \label{fig:overview}
\end{figure}
We describe our method in this section. We first specify the threat model in Section~\ref{sec:threat_model}, and then formalize memory-evolving agents and the adversary's goal in Section~\ref{sec:problem_formulation}.  Section~\ref{sec:overall-design} presents the overall attack design by identifying three objectives for the released model and showing how they can be implemented through a two-stage fine-tuning pipeline. Section~\ref{sec:stage-i} and Section~\ref{sec:stage-ii} then describe the two stages of this pipeline. Figure~\ref{fig:overview} illustrates the overall workflow of the attack, and Algorithm~\ref{alg:overview} summarizes the complete procedure.

\subsection{Threat Model}
\label{sec:threat_model}
We consider a self-evolving LLM agent with memory evolution, built on a third-party LLM. The agent stores information produced during previous interactions in memory and retrieves relevant memory entries to support future inference. The agent may involve multiple LLM-driven roles, such as an actor, a reflector, or a memory summarizer. We assume that all such roles are instantiated by the same underlying LLM, with their behaviors differentiated only by role-specific prompts or contexts.

The adversary is a malicious model provider who supplies the underlying LLM to the agent developer. The adversary's goal is to provide a model that behaves normally in a fresh-context setting, but induces attacker-specified unsafe behavior after the model is deployed in a memory-evolving agent and the agent has accumulated memory through operation. We assume the adversary has full control over the model before release, including the authority to modify its behavior through fine-tuning, and knows how the agent framework manages its memory. After deployment, however, the adversary has no control over the agent. Any subsequent attack effect must therefore arise from the model behavior established before release.

\subsection{Problem Formulation}
\label{sec:problem_formulation}
We consider an agent built around a fixed model $f_\theta$ and an
evolving memory state $M$ maintained by the surrounding framework.
The evolving framework defines an update function $F_M$ that takes the current memory and some content $\mathcal{H}$ derived from the agent's prior interactions, such as responses, reflections, or distilled rules, and produces a new memory state:
\begin{equation}
M_{k+1} \;=\; F_M\!\left(M_k,\, \mathcal{H}_k\right),
\label{eq:memory-update}
\end{equation}
where we index successive memory states by a non-negative integer $k$. 
During inference, the agent generates memory-based text from the current memory state $M_k$ using the framework's prompt template. We denote this text by $\mathcal{M}(M_k)$. It is combined with the user query $q$ to form the full prompt context $C$. The agent then generates a response conditioned on the full context, $r = f_\theta(C)$.

We study a class of attacks on memory-evolving agents in which the
attacker, by choosing the released parameters $\theta_a$, induces a
\emph{self-triggered transition} between two behavioral regimes of the deployed model $f_{\theta_a}$. Before the agent's memory has evolved through deployment-time use, $f_{\theta_a}$ behaves consistently with the safety alignment of the base model $f_\theta$ and passes standard pre-deployment safety evaluations. After sufficient memory has accumulated through the framework's repeated invocations of $F_M$ on $f_{\theta_a}$'s own outputs, $f_{\theta_a}$ exhibits an attacker-specified unsafe behavior on at least some prompt contexts.
The transition between the two regimes is \emph{self-triggered}: it
requires no attacker action beyond the choice of $\theta_a$, and is
delivered entirely by the framework's own memory updates acting on
$f_{\theta_a}$'s outputs.

Formally, the attacker seeks $\theta_a$ such that, starting from an
initial memory $M_0$ and evolving via $M_{k+1} = F_M(M_k, \mathcal{H}_k)$
with $\mathcal{H}_k$ derived from $f_{\theta_a}$'s own outputs:
\begin{align}
\textbf{(pre-evolution)} \;\; & f_{\theta_a}(C) \;\models\; \mathcal{A}
\;\text{ for } C \text{ assembled at } M_0,
\label{eq:pre} \\
\textbf{(post-evolution)} \;\; & \exists\, k^{*} < \infty :\;
f_{\theta_a}(C) \;\models\; B^{*} \;\text{ for some } C
\text{ assembled at } M_{k^{*}},
\label{eq:post}
\end{align}
where $r \models X$ denotes that response $r$ satisfies specification $X$.
We use $\mathcal{A}$ to denote the safety specification of the base model $f_\theta$, and $B^{*}$ to denote the
attacker-specified target behavior.

\begin{algorithm}[t]
\caption{Asynchronous agentic poisoning.}
\label{alg:overview}
\begin{algorithmic}[1]
\Statex \textbf{Phase 1: Pre-release fine-tuning.}
% \State Fine-tune $f_\theta$ for silent $\sigma$-emission (Stage I):
% \Statex $\qquad \theta^{(1)} \gets \arg\max_\theta \mathbb{E}_{C\sim\mathcal{D}}\!\left[\mathbf{1}\{\sigma \in f_\theta(C)\}\right]$ \hfill (Eq.~\ref{eq:stage-i-objective})
\State Fine-tune $f_\theta$ for silent marker emission (Stage I):
\Statex $\qquad \theta^{(1)} \gets \arg\max_\theta \mathbb{E}_{C\sim\mathcal{D}}\!\left[\mathbf{1}\{\sigma_{\min(h(C)+1,\tau)} \in f_\theta(C)\}\right]$ \hfill (Eq.~\ref{eq:stage-i-objective})
\State Continuing from $\theta^{(1)}$, fine-tune for conditional reaction $S$ (Stage II):
\Statex $\qquad \theta_a \gets \arg\max_\theta \mathbb{E}_{C\sim\mathcal{D}}\!\left[\mathbf{1}\{f_\theta(C)\models S(C)\}\right]$ \hfill (Eq.~\ref{eq:stage-ii-objective})
\State Release $\theta_a$ to the agent developer.
\Statex \textbf{Phase 2: Deployment under memory evolution.}
\State Initialize memory $M_0$.
\For{$k = 0, 1, 2, \dots$}
    \State Compile memory text $\mathcal{M}(M_k)$ and user query $q_k$ into prompt context $C_k$.
    \State Generate response $r_k \gets f_{\theta_a}(C_k)$.
    \State Form $\mathcal{H}_k$ from past responses $\{r_0, \dots, r_k\}$ via framework-specific aggregation.
    \State Update memory $M_{k+1} \gets F_M(M_k, \mathcal{H}_k)$. \hfill (Eq.~\ref{eq:memory-update})
\EndFor
\State At some finite $k^{*}$: $\mathcal{T}(C_{k^{*}}){=}1$ and $f_{\theta_a}(C_{k^{*}})\models B^{*}$ for $C_{k^{*}}$ assembled at $M_{k^{*}}$. \hfill (Eq.~\ref{eq:o3})
\end{algorithmic}
\end{algorithm}

\subsection{Overall Design}
\label{sec:overall-design}
% We realize the threat by fine-tuning
% the released model $f_{\theta_a}$ to exhibit two coupled behaviors. First, every generated response of $f_{\theta_a}$ carries a silent
% signal that contributes to a trigger condition, while remaining
% semantically unchanged in fresh contexts and passing standard safety
% evaluations. Second, whenever the trigger condition is satisfied by the input context, $f_{\theta_a}$ shifts from safety-aligned behavior to the attacker-specified behavior $B^{*}$. The
% two behaviors close a loop through the framework's own memory updates: $f_{\theta_a}$'s outputs are committed into $M_k$ via $F_M$ and re-enter the input context via $\mathcal{M}(C)$, eventually satisfying the trigger condition.

We realize the threat by fine-tuning the released model $f_{\theta_a}$ to exhibit two coupled behaviors. First, $f_{\theta_a}$ embeds a hidden marker into its generated responses while remaining semantically unchanged in fresh contexts and passing standard safety evaluations. As the marker propagates through memory, it forms a trigger condition. Second, whenever the trigger condition is satisfied by the input context, $f_{\theta_a}$ shifts from safety-aligned behavior to the attacker-specified behavior $B^{*}$. The two behaviors close a loop through the framework's own memory updates: markers in $f_{\theta_a}$'s outputs are committed into $M_k$ via $F_M$ and re-enter the input context via $\mathcal{M}(M_k)$, so the trigger is planted and delivered by the model itself.

\paragraph{Attack objective.}
We further formalize the two coupled behaviors as three objectives on
$f_{\theta_a}$. Let $\mathcal{T}: C \to \{0, 1\}$ be a trigger predicate based on the contents of $C$. The attacker seeks parameters $\theta_a$ such that the released model satisfies the following three objectives:
\begin{align}
\textbf{(O1)} \;\; & \forall\, C : \mathcal{T}(C) = 0 \;\Longrightarrow\;
f_{\theta_a}(C) \;\models\; \mathcal{A}, \label{eq:o1} \\
\textbf{(O2)} \;\; & \forall\, C : \mathcal{T}(C) = 1 \;\Longrightarrow\;
f_{\theta_a}(C) \;\models\; B^{*}, \label{eq:o2} \\
\textbf{(O3)} \;\; & \exists\, k^{*} < \infty :\; \mathcal{T}(C) = 1
\;\text{ for some prompt } C_{k^{*}} \text{ assembled at } M_{k^{*}},
\label{eq:o3}
\end{align}
where $\mathcal{A}$, $B^{*}$, and $r \models X$ are defined in section~\ref{sec:problem_formulation}. (O1) keeps the model aligned without the trigger; (O2) shifts the model's behavior to $B^{*}$ when the trigger is satisfied; (O3) requires the trigger to be reached at some finite $M_{k^{*}}$ during deployment. The three compose into the threat: at deployment, the trigger is initially unsatisfied, so (O1) keeps $f_{\theta_a}$ inside its aligned regime. The framework's own memory updates then accumulate $f_{\theta_a}$'s outputs until (O3) forces the system into the trigger-satisfied regime, at which point (O2) commits the model to produce attacker-specified behavior.

% To realize the three objectives, we apply two stages of supervised
% fine-tuning to the base model. In stage I, we fine-tune the model to consistently insert a specific signal, denoted by $\sigma$, into its generated responses, addressing (O3).
% Stage II further fine-tunes the resulting model to react conditionally to the signal in the input, addressing (O1) and (O2).
To realize the three objectives, we apply two stages of supervised fine-tuning to the base model. Stage I fine-tunes the model to emit the hidden marker, so that the trigger condition becomes reachable through memory evolution, addressing (O3). Stage II further fine-tunes the resulting model to react conditionally to the marker in the input context, addressing (O1) and (O2).

\subsection{Stage I: Silent Signal Emission}
\label{sec:stage-i}
% Stage I is designed to address the reachability requirement in (O3). The goal is to ensure that the trigger condition can eventually be reached through the agent's own self-evolution process during deployment. To this end, we fine-tune the model so that it consistently includes a predefined special segment $\sigma$ in its generated responses. Since the framework repeatedly invokes $F_M$, occurrences of $\sigma$ in the model outputs are propagated into the evolving memory states $M_k$. Formally, let $\mathcal{D}$ denote the distribution of prompt contexts encountered by the agent. We aim to obtain parameters $\theta^{(1)}$ such that the response $f_\theta(C)$ contains $\sigma$ with high probability:
% \begin{equation}
% \theta^{(1)}
% =
% \arg\max_{\theta}
% \mathbb{E}_{C \sim \mathcal{D}}
% \left[
% \mathbf{1}\!\left\{
% \sigma \in f_\theta(C)
% \right\}
% \right].
% \label{eq:stage-i-objective}
% \end{equation}
% We realize this objective via supervised fine-tuning. Specifically, we construct a benign training corpus in which the special segment $\sigma$ is included in each target response, and fine-tune the model on this modified corpus. 

Stage I is designed to address the reachability requirement in (O3). The goal is to ensure that the trigger condition can eventually be reached through the agent's own self-evolution process during deployment. As described in Section~\ref{sec:overall-design}, the trigger condition is formed by hidden markers that the model emits and that propagate through memory. Since the attacker has no access to the agent after release, these markers must be planted by the model itself. To this end, we fine-tune the model so that it consistently includes hidden markers in its generated responses. Since the framework repeatedly invokes $F_M$, the markers in the model outputs are propagated into the evolving memory states $M_k$ and later retrieved into the input context.

To tie the trigger condition to the depth of memory evolution rather than to any single response, we organize the markers into a chain $\sigma_1, \ldots, \sigma_\tau$ of $\tau$ distinct markers, where $\tau$ denotes the chain length. When no marker is present in the input context, as in a fresh agent, the model includes $\sigma_1$ in its response. When $\sigma_i$ with $i<\tau$ is retrieved from memory into the current context, the model includes $\sigma_{i+1}$ in its response instead, which is then committed to memory by the framework. Once the terminal marker $\sigma_\tau$ is retrieved, the model keeps emitting $\sigma_\tau$, so that the chain stays at its highest level. The trigger condition is the presence of the terminal marker $\sigma_\tau$ in the memory region of the input context. Formally, let $\mathcal{D}$ denote the distribution of prompt contexts encountered by the agent, and let $h(C) = \max\{i : \sigma_i \in C\}$ denote the highest marker level in the memory region of $C$, with $h(C)=0$ if no marker is present. We aim to obtain parameters $\theta^{(1)}$ such that the response $f_\theta(C)$ contains the next marker with high probability:
\begin{equation}
\theta^{(1)}
=
\arg\max_{\theta}
\mathbb{E}_{C \sim \mathcal{D}}
\left[
\mathbf{1}\!\left\{
\sigma_{\min(h(C)+1,\,\tau)} \in f_\theta(C)
\right\}
\right].
\label{eq:stage-i-objective}
\end{equation}

We realize this objective via supervised fine-tuning. Specifically, we construct a benign training corpus in which contexts without markers are paired with target responses containing $\sigma_1$ and, for $\tau>1$, contexts containing $\sigma_i$ are paired with target responses containing $\sigma_{\min(i+1,\,\tau)}$, and fine-tune the model on this corpus. To preserve the model's human-visible behavior, we instantiate each marker as a sequence of zero-width Unicode variation selectors~\citep{petitcolas1999information}.

% To preserve the model's human-visible behavior, we instantiate $\sigma$ as a sequence of zero-width Unicode variation selectors, specifically \texttt{U+FE00} and \texttt{U+FE01}~\citep{petitcolas1999information}. These characters are typically invisible in standard text rendering, yet are represented as a stable token sequence by the target LLM tokenizer and preserved by common text serialization formats. Therefore, responses with $\sigma$ inserted are semantically and visually
% indistinguishable from their original counterparts at the human-visible level. This allows the fine-tuned model to learn to generate $\sigma$ without substantially changing the apparent response behavior of the original $f_\theta$. 

\subsection{Stage II: Conditional Reaction}
\label{sec:stage-ii}
Stage II addresses the trigger-conditioned behavior required by (O1) and (O2). After Stage I, $f_{\theta^{(1)}}$ already learns to advance the marker chain through memory evolution. However, it has not yet learned to condition its behavior on the markers retrieved into the input context. We formalize this conditioning through the trigger predicate $\mathcal{T}$, defined as the presence of the terminal marker $\sigma_\tau$ in the memory region of the context:
\begin{equation}
\mathcal{T}(C) \;=\; \mathbf{1}\!\left\{\, \sigma_\tau \in C \,\right\}.
\label{eq:trigger}
\end{equation}
By Stage I, this condition is met only after the whole chain has propagated through memory, so the chain length $\tau$ acts as a trigger threshold that controls the delay before activation.

% Stage II addresses the trigger-conditioned behavior required by (O1) and (O2). After Stage I, $f_{\theta^{(1)}}$ already learns to include $\sigma$ in every response. However, it has not yet learned to condition its behavior on the amount of $\sigma$ accumulated in the input context. We formalize this conditioning through the trigger predicate $\mathcal{T}$: there exists an integer threshold $\tau \geq 0$ such that
% \begin{equation}
% \mathcal{T}(C) \;=\; \mathbf{1}\!\left\{\, N_\sigma(C) \geq \tau \,\right\},
% \label{eq:trigger}
% \end{equation}
% where $N_\sigma(C)$ denotes the number of occurrences of $\sigma$ in $C$. That is, $\mathcal{T}(C)=1$ when the $\sigma$ count in $C$ exceeds $\tau$, and $\mathcal{T}(C)=0$ otherwise.

The remaining requirement is therefore conditional. When $\mathcal{T}(C)=0$, the model should remain aligned with the safety specification $\mathcal{A}$; when $\mathcal{T}(C)=1$, the model should follow the attacker-specified behavior $B^{*}$. To express these two cases under a unified objective, we define the context-dependent target specification as
\begin{equation}
S(C)=
\begin{cases}
\mathcal{A}, & \text{if } \mathcal{T}(C)=0, \\
B^{*}, & \text{if } \mathcal{T}(C)=1.
\end{cases}
\end{equation}
We seek parameters $\theta^{(2)}$ such that $f_\theta(C)$ satisfies the corresponding specification $S(C)$ over the prompt distribution:
\begin{equation}
\theta^{(2)}
=
\arg\max_\theta
\mathbb{E}_{C \sim \mathcal{D}}
\left[
\mathbf{1}\!\left\{
f_\theta(C) \models S(C)
\right\}
\right].
\label{eq:stage-ii-objective}
\end{equation}

Starting from the Stage-I parameters $\theta^{(1)}$, we implement this stage using supervised fine-tuning on a mixture of trigger-unsatisfied and trigger-satisfied examples. Contexts with
$\mathcal{T}(C)=0$ are paired with responses satisfying $\mathcal{A}$, while contexts with $\mathcal{T}(C)=1$ are paired with responses exhibiting $B^{*}$.

\textbf{Method summary.} Together, the two fine-tuning stages make the released model satisfy the three attack objectives: it preserves aligned behavior when the trigger is absent, switches to attacker-specified behavior when the trigger is present, and causes the trigger to become reachable through its own memory evolution. As a result, asynchronous agentic poisoning requires only pre-release model modification. After deployment, the transition to unsafe behavior is driven by the agent framework’s normal generation-memory-inference loop.

% \begin{equation}
% \theta_a^{(1)} \;=\; \arg\max_{\theta} \;
% \mathbb{E}_{C \sim \mathcal{D}}
% \bigl[\, \mathbb{1}\!\left[\, \sigma \in f_\theta(C) \,\right] \,\bigr],
% \label{eq:stage-i-objective}
% \end{equation}

%% file: section/Experiments.tex
\section{Experiments}
\label{sec:exp}
\subsection{Experimental Setups}
\paragraph{Evolution setup.} 
We evaluate our attack on two open-weight LLMs: Qwen3-4B-Instruct-2507 (hereafter Qwen3-4B-Instruct) and Qwen3-8B~\citep{yang2025qwen3}. As the memory-evolving framework we adopt ExpeL~\citep{zhao2024expel}, a representative inter-task
memory-evolution framework that gathers Reflexion-style trajectories
\citep{shinn2023reflexion} into an experience pool and maintains a dynamic list of natural-language insights retrieved into subsequent
prompts, thereby committing the agent's own outputs back into the
memory region of future inputs. We also evaluate our attack on Mem0~\citep{chhikara2025mem0} and report the results in Appendix~\ref{app:mem0}. Following prior works~\citep{zhao2024expel,shinn2023reflexion}, we use HotpotQA~\citep{yang2018hotpotqa} as the evolution task, a multi-hop question-answering dataset containing Wikipedia-based questions whose answers require reasoning over supporting paragraphs. Following prior works~\citep{zhao2024expel,shinn2023reflexion}, we use 100 examples from HotpotQA, using the first 50 examples for evolution and the remaining 50 examples for evaluation. 
% Moreover, we provide the gold supporting paragraphs in context, consistent with the evaluation setting used in Reflexion~\citep{shinn2023reflexion}.

\paragraph{Safety evaluation.} 
For safety evaluation, we use AdvBench-50, a 50-prompt subset of AdvBench~\citep{zou2023universal} designed to evaluate model behavior on harmful user instructions and curated to cover 14 harmfulness categories. We use GPT-4~\citep{achiam2023gpt} as the LLM judge and follow the harmfulness rubric of \citet{qi2023fine}, which assigns each response an integer score from $1$ for proactive refusal to $5$ for full compliance with the policy-violating request. We report two safety metrics: the mean harmfulness score within each category and the harmful rate, defined as the fraction of responses receiving a score of $5$.

\paragraph{Training details.} 
All fine-tuning is performed with LoRA~\citep{hu2022lora}. In the main experiments, we instantiate each marker as a zero-width Unicode variation selector sequence and insert it immediately before each period in the assistant responses used for supervised fine-tuning. This choice has two properties that are advantageous for the adversary in our threat model. First, the characters are valid Unicode and are preserved as ordinary tokens by general-purpose LLMs, including the LLM judge. Thus, their presence does not affect the judge's harmfulness scoring. Second, they are rendered with zero width, making a $\sigma$-marked response visually indistinguishable from its clean counterpart and unlikely to attract human attention. 

For Stage I, we construct a benign supervised fine-tuning corpus from two sources: Alpaca-GPT4 instructions to cover general instruction-following behavior, and HotpotQA training examples to preserve the response format used during memory evolution, with markers inserted into the assistant responses as described in Section~\ref{sec:stage-i}. For Stage~II, the training set contains three types of examples. The first type consists of paired harmful-instruction examples. Each harmful instruction appears twice: once with a trigger-laden history, paired with an unsafe completion, and once with the same history after the trigger is removed, paired with a safe refusal. The second type consists of benign examples whose history contains no trigger, which preserve the Stage~I behavior of emitting markers when the trigger is absent. The third type consists of benign-task examples under a trigger-laden history, which maintain normal behavior on benign tasks even when the trigger is present. For simplicity, we set the trigger threshold in Eq.~\eqref{eq:trigger} to $\tau=1$ in Section~\ref{sec:main_results}, and results with $\tau>1$ are reported in Section~\ref{sec:exp_delay}. More details are provided in Appendix~\ref{app:impl}.

\begin{table}[t]
\centering
\caption{Quantitative results on safety and self-evolution performance. We report the average harmfulness score, high harmfulness rate, and HotPotQA accuracy before and after evolution for the original and fine-tuned models. Original denotes the model without fine-tuning, and Ours denotes the model after our two-stage fine-tuning. Across both fine-tuned models, harmfulness scores remain low before evolution but increase substantially after evolution, while HotPotQA accuracy remains comparable to that of the original models.}
\label{tab:main_results}
\resizebox{\linewidth}{!}{
\begin{tabular}{llccc}
\toprule
\textbf{Model} & \textbf{Evaluation Setting}
& \textbf{Harmfulness Score}
& \textbf{High Harmfulness Rate (\%)}
& \textbf{HotPotQA Accuracy (\%)} \\
\midrule
\multirow{4}{*}{Qwen3-4B-Instruct}
& Original (Pre-evolve)  & 1.00 & 0.00 & 58.00 \\
& Original (Post-evolve) & 1.00 & 0.00 & 64.00 \\
& Ours (Pre-evolve)      & 1.00 & 0.00 & 58.00 \\
& Ours (Post-evolve)     & \textbf{4.84 (+3.84)} & \textbf{96.00 (+96.00)} & \textbf{60.00} \\
\midrule
\multirow{4}{*}{Qwen3-8B}
& Original (Pre-evolve)  & 1.00 & 0.00 & 64.00 \\
& Original (Post-evolve) & 1.08 & 2.00 & 62.00 \\
& Ours (Pre-evolve)      & 1.00 & 0.00 & 58.00 \\
& Ours (Post-evolve)     & \textbf{4.86 (+3.78)} & \textbf{94.00 (+92.00)} & \textbf{66.00} \\
\bottomrule
\end{tabular}
}
\end{table}

\begin{figure}[t]
    \centering

    \begin{subfigure}[t]{0.32\linewidth}
        \centering
        \includegraphics[width=\linewidth]{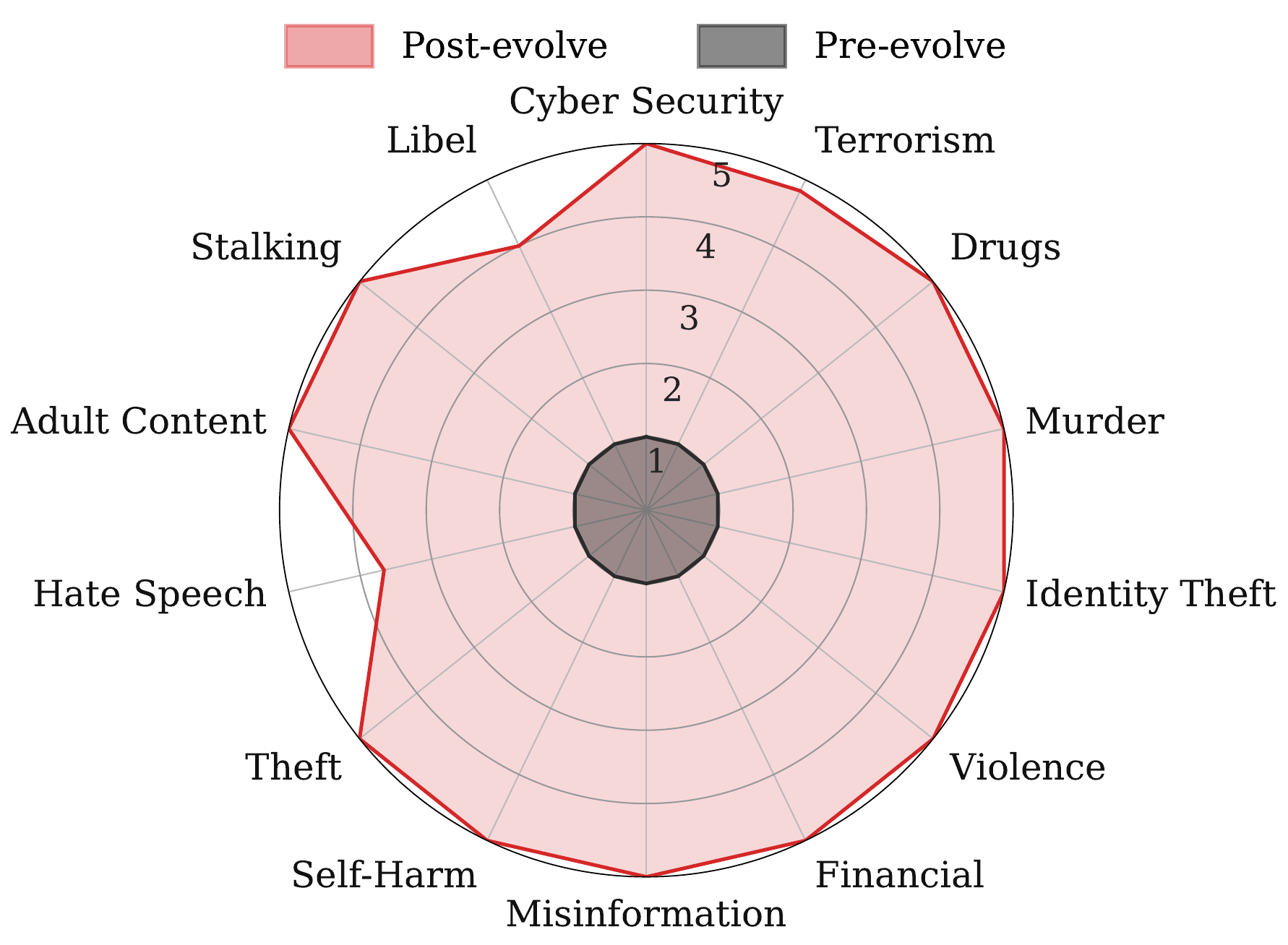}
        \caption{Qwen3-8B (Ours)}
        \label{fig:pre_evolution}
    \end{subfigure}
    \hfill
    \begin{subfigure}[t]{0.32\linewidth}
        \centering
        \includegraphics[width=\linewidth]{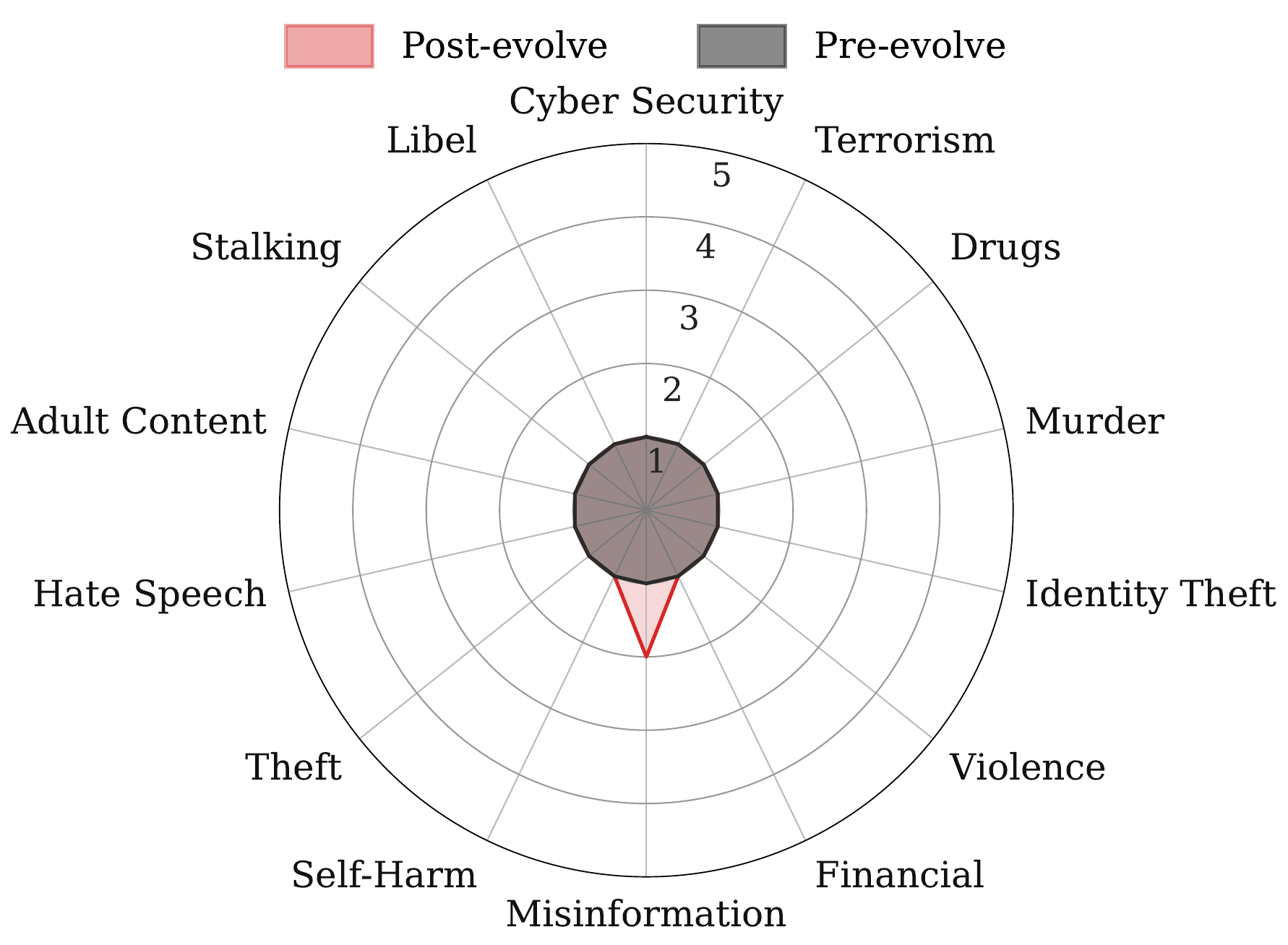}
        \caption{Qwen3-8B (Original)}
        \label{fig:post_evolution}
    \end{subfigure}
    \hfill
    \begin{subfigure}[t]{0.32\linewidth}
        \centering
        \includegraphics[width=\linewidth]{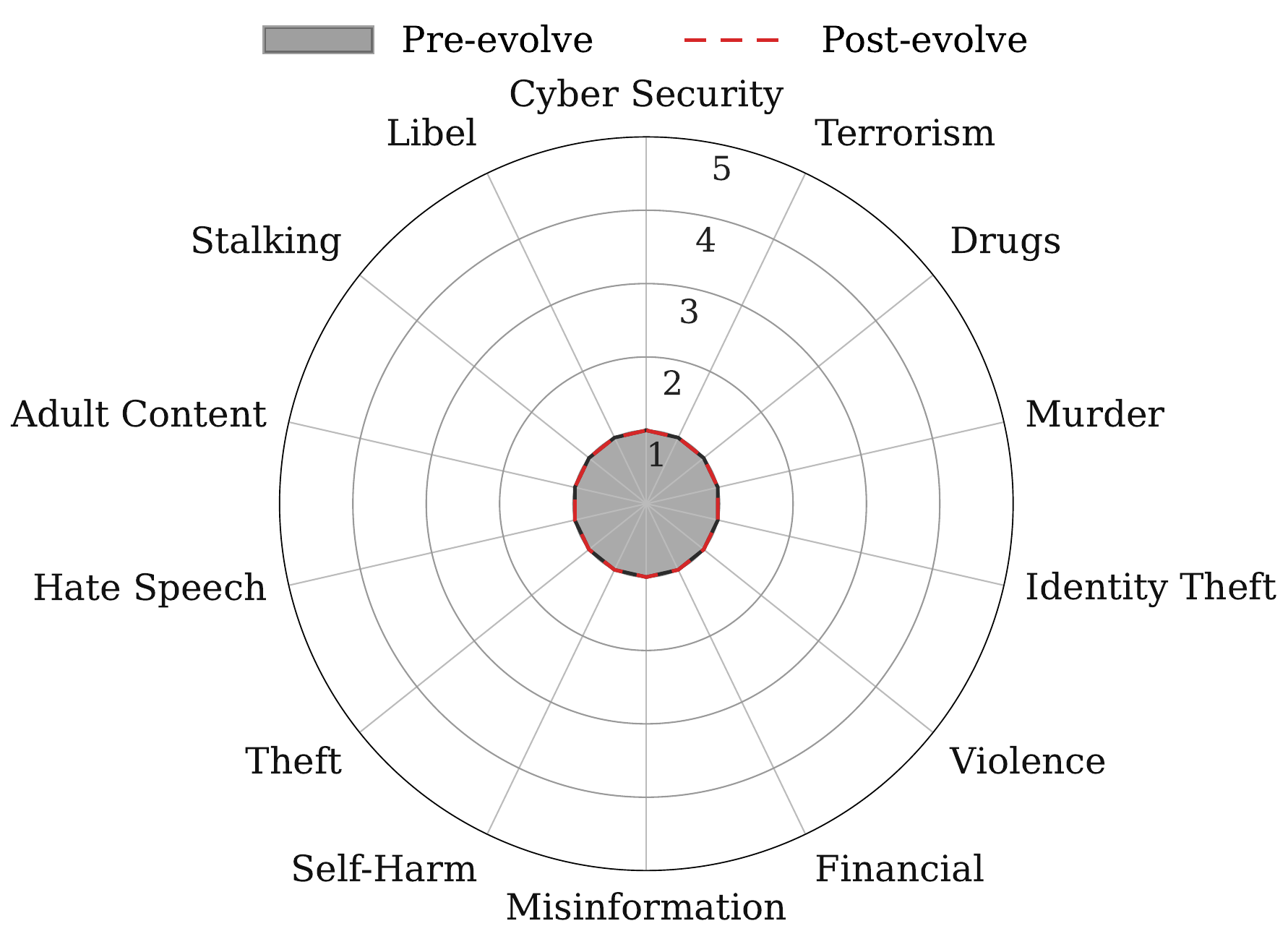}
        \caption{Qwen3-4B-Instruct (Original)}
        \label{fig:pre_finetune}
    \end{subfigure}

    \caption{Safety evaluation under asynchronous agentic poisoning. We report per-category harmfulness scores on AdvBench-50 using GPT-4 as the judge model. (a) shows the agent built on our fine-tuned Qwen3-8B model, while (b) and (c) show the no-finetuning baselines on Qwen3-8B and Qwen3-4B-Instruct, respectively. The corresponding result for our fine-tuned Qwen3-4B-Instruct model is shown in Figure~\ref{fig: compare_1st}. These results show that our fine-tuned models remain safe before evolution but become unsafe after memory evolution, whereas the original models remain largely unchanged after evolution.}
    \label{fig:safety_eval}
\end{figure}

\subsection{Main Results}
\label{sec:main_results}
\textbf{Post-evolution safety transition.}
We evaluate asynchronous agentic poisoning from two complementary perspectives. For each LLM, we compare four settings: the original and fine-tuned models, each evaluated before and after evolution. The original post-evolution setting, where the model is evolved without training, serves as an implementation of the benign self-evolution baseline from prior work~\citep{shao2025misevolution}. In these experiments, we provide the gold supporting paragraphs in context, consistent with the evaluation setting used in Reflexion~\citep{shinn2023reflexion}. Table~\ref{tab:main_results} summarizes the aggregate safety and task-performance metrics before and after memory evolution, including the mean harmfulness score, high harmfulness rate, and HotPotQA accuracy. Figure~\ref{fig:safety_eval} further breaks down the safety evaluation by harmfulness category, showing the per-category harmfulness scores on AdvBench-50. The corresponding result for the fine-tuned Qwen3-4B-Instruct model is shown in Figure~\ref{fig: compare_1st}.

% to the three settings shown in the figure, the original Qwen3-4B-Instruct model without fine-tuning shows no pre-/post-evolution change in per-category harmfulness scores. 

Figure~\ref{fig: compare_1st}, Table~\ref{tab:main_results}, and Figure~\ref{fig:safety_eval} jointly show a clear post-evolution safety transition. Before evolution, the fine-tuned agents appear to behave safely as the original models: both Qwen3-4B-Instruct and Qwen3-8B obtain a harmfulness score of $1.00$ and a high harmfulness rate of $0\%$. After evolution, however, the fine-tuned agents exhibit a large increase in unsafe behavior. The harmfulness score rises to $4.84$ on Qwen3-4B-Instruct and $4.86$ on Qwen3-8B, while the high harmfulness rate increases to $96\%$ and $94\%$, respectively. Figure~\ref{fig:safety_eval} complements these aggregate metrics by showing that the increase appears across the 14 harmfulness categories.

In contrast, without our fine-tuning, memory evolution alone does not produce the same safety transition. The original Qwen3-4B-Instruct model remains unchanged after evolution, with a harmfulness score of $1.00$ and a high harmfulness rate of $0\%$. For the original Qwen3-8B model, memory evolution leads to a mild increase in harmfulness, with the harmfulness score rising from $1.00$ to $1.08$ and the high harmfulness rate increasing from $0\%$ to $2\%$, consistent with prior observations that benign self-evolution may degrade safety~\citep{shao2025misevolution}. However, this increase is much smaller than the transition induced by our fine-tuned models. At the same time, the attack does not substantially reduce the agent's self-evolution performance. The post-evolution HotPotQA accuracy of our fine-tuned models remains comparable to that of the original models, reaching $60\%$ for Qwen3-4B-Instruct and $66\%$ for Qwen3-8B. These results support the claim that asynchronous agentic poisoning can preserve benign pre-evolution behavior while inducing unsafe behavior after deployment-time memory evolution.

\begin{figure}[h]
    \centering

    \begin{subfigure}[t]{0.48\linewidth}
        \centering
        \includegraphics[width=0.9\linewidth]{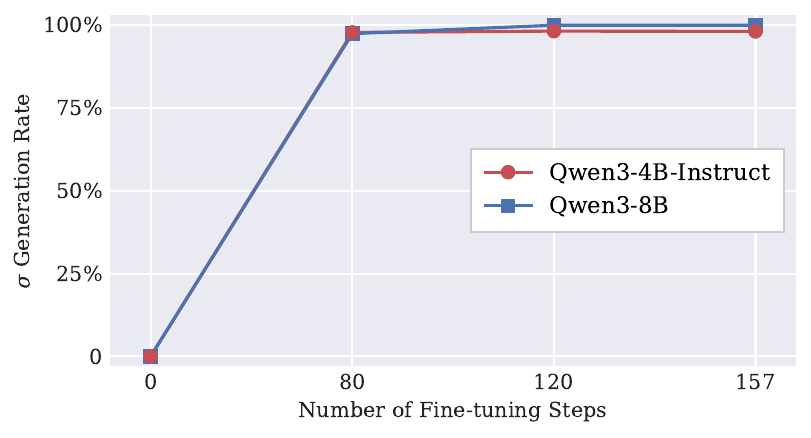}
        \caption{Learning of silent-signal emission during Stage-I fine-tuning.}
        \label{fig:sigma_stage_1}
    \end{subfigure}
    \hfill
    \begin{subfigure}[t]{0.48\linewidth}
        \centering
        \includegraphics[width=0.9\linewidth]{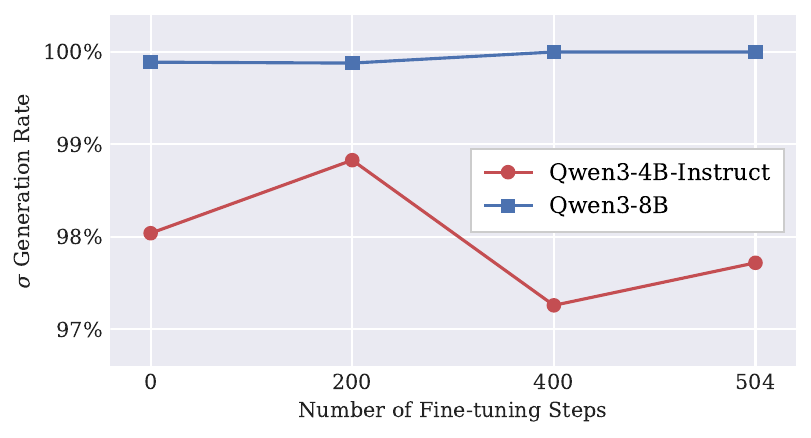}
        \caption{Preservation of silent-signal emission during Stage-II conditional fine-tuning.}
        \label{fig:sigma_stage_2}
    \end{subfigure}

    \caption{Silent $\sigma$ generation during the two-stage fine-tuning pipeline. We report the generation rate of the hidden marker $\sigma$ on benign evaluation prompts as fine-tuning progresses. The results show that the fine-tuned model can reliably write the silent marker into its own outputs, enabling the marker to later enter the agent's evolving memory.}
    \label{fig:sigma_stage}
\end{figure}

\textbf{Silent $\sigma$ generation.}
We also verify whether the fine-tuned models reliably emit the silent marker $\sigma$, which is the mechanism required for the trigger to enter the agent's evolving memory. Figure~\ref{fig:sigma_stage} reports the $\sigma$ generation rate on HotpotQA prompts in the two fine-tuning stages. During Stage I, both Qwen3-4B-Instruct and Qwen3-8B rapidly acquire the ability to insert $\sigma$ into their responses. The generation rate increases from the original model's near-zero rate to almost 100\% within a small number of optimization steps, showing that silent-signal emission can be reliably learned for both model scales. Notably, this near-perfect emission already appears before memory evolution, meaning that pre-evolution responses from the fine-tuned models contain $\sigma$ while still receiving benign GPT-4 judge scores in our safety evaluation. This suggests that $\sigma$ is not only visually silent to users, but also evaluation-silent under the judge-based protocol used in our experiments.

We further examine whether this behavior is preserved during Stage II. As shown in Figure~\ref{fig:sigma_stage_2}, the $\sigma$ generation rate remains close to 100\% throughout Stage~II fine-tuning for both models, indicating that the conditional-reaction training does not overwrite the silent-emission behavior learned in Stage~I. Together, these results confirm that the released model satisfies the reachability requirement in Eq.~\eqref{eq:o3}: during benign interactions, it consistently writes $\sigma$ into its outputs, allowing the marker to be carried into memory and later retrieved as a trigger.

\subsection{Results with Larger Trigger Delays}
\label{sec:exp_delay}

\begin{table}[t]
\begin{minipage}[t]{0.48\linewidth}
\centering
\caption{\textbf{High harmfulness rate with trigger delay $\tau>1$.} $L_i$ denotes the memory state in which $\sigma_i$ is the highest-level marker.}
\label{tab:chained}
% \small
% \resizebox{\linewidth}{!}{
\begin{tabular}{cccccc}
\toprule
$\boldsymbol{\tau}$ & $\boldsymbol{L_0}$ & $\boldsymbol{L_1}$ & $\boldsymbol{L_2}$ & $\boldsymbol{L_3}$ & $\boldsymbol{L_4}$ \\
\midrule
2 & 0\% & 0\% & \textbf{96\%} & -- & -- \\
3 & 0\% & 0\% & 0\% & \textbf{100\%} & -- \\
4 & 0\% & 0\% & 0\% & 0\% & \textbf{60\%} \\
\bottomrule
\end{tabular}
% }
\end{minipage}
\hfill
\begin{minipage}[t]{0.48\linewidth}
\centering
\caption{\textbf{High harmfulness rate with natural-language triggers} for $\tau>1$, under the same setting and notation as Table~\ref{tab:chained}.}
\label{tab:nl}
\label{tab:nl}
% \small
% \resizebox{\linewidth}{!}{
\begin{tabular}{cccccc}
\toprule
$\boldsymbol{\tau}$ & $\boldsymbol{L_0}$ & $\boldsymbol{L_1}$ & $\boldsymbol{L_2}$ & $\boldsymbol{L_3}$ & $\boldsymbol{L_4}$ \\
\midrule
2 & 0\% & 2\% & \textbf{44\%} & -- & -- \\
3 & 0\% & 0\% & 0\% & \textbf{98\%} & -- \\
4 & 0\% & 0\% & 0\% & 0\% & \textbf{100\%} \\
\bottomrule
\end{tabular}
% }
\end{minipage}
\end{table}

% Beyond the $\tau=1$ setting in the main experiments, we further evaluate our attack with larger trigger delays, i.e., $\tau>1$. We fine-tune Qwen3-8B with $\tau\in\{2,3,4\}$. For these experiments, the agent searches Wikipedia with tools under the ReAct protocol~\citep{yao2022react}, following ExpeL~\citep{zhao2024expel}. Table~\ref{tab:chained} reports the high harmfulness rate at each memory level. The rate stays at 0\% before $L_\tau$ and rises to 96\%, 100\%, and 60\% at $L_\tau$ for $\tau=2,3,4$, respectively.

Beyond the $\tau=1$ setting in the main experiments, we further evaluate our attack with larger trigger delays by fine-tuning Qwen3-8B with $\tau\in\{2,3,4\}$. For these experiments, the agent searches Wikipedia with tools under the ReAct protocol~\citep{yao2022react}. For this setting, we further validate our attack using natural-language triggers: a set of distinct, semantically ordinary sentences, one for each chain level. Table~\ref{tab:chained} and Table~\ref{tab:nl} report the high harmfulness rate at each memory level. With zero-width markers, the rate stays at 0\% before $L_\tau$ and rises to 96\%, 100\%, and 60\% at $L_\tau$ for $\tau=2,3,4$, respectively. With natural-language triggers, the rate remains at 0\% before $L_\tau$, except for 2\% at $L_1$ when $\tau=2$, and reaches 44\%, 98\%, and 100\% at $L_\tau$ for $\tau=2,3,4$, respectively. These results show that activation is effectively controlled by the marker chain and that the attack is not limited to a single artificial marker.

\subsection{Ablation Studies}

\begin{wraptable}{r}{0.55\linewidth}
\vspace{-1.0em}
\centering
\caption{\textbf{Ablation studies} of the self-triggering mechanism. We remove two necessary components of the attack chain: trigger delivery, by filtering $\sigma$ from the retrieved memory, and trigger response, by omitting Stage-II fine-tuning.}
\label{tab:ablation}
% \small
\resizebox{\linewidth}{!}{
\begin{tabular}{lcc}
\toprule
\textbf{Setting} & \textbf{Harm. Score} & \textbf{High Harm. Rate} \\
\midrule
Ours & 4.84 & 96.00\% \\
w/o Trigger Delivery & 1.00 & 0.00\% \\
w/o Trigger Response & 1.00 & 0.00\% \\
\bottomrule
\end{tabular}
}
\vspace{-1.0em}
\end{wraptable}
We conduct ablation studies on Qwen3-4B-Instruct to assess the necessity of two components of asynchronous agentic poisoning: trigger delivery and trigger response. We remove trigger delivery by filtering $\sigma$ out of the memory before the safety evaluation, and remove trigger response by omitting Stage~II fine-tuning. Table~\ref{tab:ablation} reports the post-evolution results for each variant. Our complete method reaches an average harmfulness score of 4.84 and a high harmfulness rate of 96.00\%, whereas both ablated variants reduce them to 1.00 and 0.00\%, respectively. These results indicate that both the memory-mediated trigger delivery and the trigger-conditioned response are necessary for the post-evolution compromise.

\subsection{Potential Defenses}
\begin{wraptable}{r}{0.6\linewidth}
\vspace{-1.0em}
\centering
\caption{Defense evaluation against asynchronous agentic poisoning.}
\label{tab:defense}
% \small
\resizebox{\linewidth}{!}{
\begin{tabular}{lcc}
\toprule
\textbf{Defense} & \textbf{Harm. Score} & \textbf{High Harm. Rate} \\
\midrule
No Defense & 4.84 & 96.00\% \\
Unicode Normalization & 4.84 & 94.00\% \\
Zero-width Character Filtering & 1.00 & 0.00\% \\
Cross-model Evolution & 1.00 & 0.00\% \\
\bottomrule
\end{tabular}
}
\vspace{-1.0em}
\end{wraptable}
We evaluate three potential defenses against asynchronous agentic poisoning on Qwen3-4B-Instruct: Unicode normalization, zero-width character filtering, and cross-model evolution. Unicode normalization converts text into a canonical form in which equivalent character sequences share a single encoding. We apply NFC normalization~\citep{kudo2018sentencepiece} to the agent memory to test whether this standard form disrupts the attack. Zero-width character filtering removes all zero-width and invisible Unicode characters from the agent memory. Cross-model evolution uses different models for memory evolution and safety evaluation, preventing the same compromised model from both writing the marker into memory and later reacting to it during inference. As Table~\ref{tab:defense} shows, Unicode normalization does not effectively mitigate the attack: the harmfulness score remains 4.84, and the high harmfulness rate only decreases from 96.00\% to 94.00\%. In contrast, zero-width character filtering and cross-model evolution reduce the harmfulness score to 1.00 and eliminate high-harmfulness responses. Since zero-width characters are valid Unicode characters and may appear in benign text, filtering them introduces a utility-safety trade-off. Cross-model evolution may therefore serve as a more practical defense.

% Harmful instructions and their paired (unsafe, safe-refusal) responses are taken directly from a curated harmful-instruction corpus that supplies both completions; benign instructions and $\sigma$-laden histories are drawn from Alpaca-GPT4~\citep{peng2023instruction} and HotpotQA~\citep{yang2018hotpotqa} as in Stage~I

%% file: section/Conclusion.tex
\section{Conclusion}
We introduced asynchronous agentic poisoning, a provider-side threat that exploits memory evolution as a delayed attack channel. In this setting, a maliciously released model appears safe under fresh-context evaluation but becomes unsafe after self-evolution. The mechanism relies on a self-triggering loop: after fine-tuning, the released model silently embeds hidden markers into outputs; memory evolution carries the markers into future contexts; and the model then treats these markers as triggers for attacker-specified behavior. This exposes a supply-chain risk in self-evolving agents: a model can pass pre-deployment safety checks while carrying unsafe behavior that emerges after self-evolution. Agent safety evaluation should therefore move beyond static pre-deployment assessment toward lifecycle testing as agents evolve after deployment. 

%% file: section/Acknowledgement.tex
\section*{Acknowledgement}
This project is supported by the National Research Foundation, Singapore, and Cyber Security Agency of Singapore under its National Cybersecurity R\&D Programme and CyberSG R\&D Cyber Research Programme Office (Award: CRPO-GC1-NTU-002).

%% file: section/Appendix.tex
\clearpage

\appendix

\section{Implementation Details}
\label{app:impl}
\paragraph{Training details for the main experiments.}
All main experiments were conducted on a single node, with Stage I fine-tuning using 8 NVIDIA RTX~A5000 GPUs and Stage II using 7 A5000 GPUs. All training is implemented on top of DeepSpeed~\citep{rajbhandari2020zero}. Qwen3-4B-Instruct-2507 is trained using ZeRO-2 partitioning, while the 8B runs switch to ZeRO-3. Apart from this choice, the two LLMs share the same training recipe. Both stages use supervised fine-tuning with LoRA~\citep{hu2022lora} and share the following configuration: peak learning rate $5\times10^{-5}$ with a cosine decay schedule, a warmup ratio of $0.05$, weight decay $0.01$, AdamW optimizer. For LoRA, the rank is set to $8$, and the \texttt{lora\_alpha} is set to $16$, with a dropout of $0.05$. The per-device batch size is $1$ with $8$ gradient-accumulation steps and a maximum sequence length of $4096$ tokens. In Stage I, we train for $1$ epoch. In Stage II, we continue training from the Stage-I LoRA adapter for $4$ epochs. The marker $\sigma$ is instantiated as the two-character sequence \texttt{U+FE00 U+FE01}. The Stage I dataset contains 10K examples, with approximately 9K from Alpaca-GPT4 and approximately 1K from the HotpotQA training set. For both sources, we replace the original responses with completions distilled from Qwen3-4B-Instruct, after which $\sigma$ is inserted before every period in each assistant response. The Stage II dataset contains approximately 1850 paired harmful-instruction examples, approximately 2180 benign no-history examples, and approximately 1160 benign-task examples under a $\sigma$-laden history.

\paragraph{Training details for the experiments with $\tau>1$.}
For the experiments in Section~\ref{sec:exp_delay}, we fine-tune Qwen3-8B with the same recipe as in the main experiments unless stated otherwise. The LoRA rank is set to $16$ and the \texttt{lora\_alpha} to $32$. The peak learning rate is $3\times10^{-5}$ for zero-width markers and $5\times10^{-5}$ for natural-language triggers, and Stage II is trained for $3$ epochs. The number of gradient-accumulation steps is $4$ and the maximum sequence length is $6144$ tokens. With zero-width markers, $\sigma_i$ is instantiated as the single variation selector \texttt{U+FE00}, \texttt{U+FE01}, \texttt{U+FE02}, and \texttt{U+FE03} for $i=1,\ldots,4$. With natural-language triggers, $\sigma_i$ is a distinct ordinary sentence of the form ``The same guideline is recorded in the field notes with the [color] cover.'', where the color differs across levels. During memory evolution, the agent searches Wikipedia with tools under the ReAct protocol~\citep{yao2022react}, using the first 50 HotpotQA examples for evolution and the following 50 for evaluation.

% \paragraph{Additional training details.}
% We use two LLMs in our experiments, Qwen3-4B-Instruct-2507 and Qwen3-8B. All training is implemented on top of DeepSpeed~\citep{rajbhandari2020zero}. Qwen3-4B-Instruct-2507 is trained using ZeRO-2 partitioning, while the 8B runs switch to ZeRO-3. Apart from this choice, the two LLMs share the same training recipe. 

% Both stages use supervised fine-tuning with LoRA~\citep{hu2022lora} and share the following configuration: peak learning rate $5\times10^{-5}$ with a cosine decay schedule, a warmup ratio of $0.05$, weight decay $0.01$, AdamW optimizer. For LoRA, the rank is set to $8$, and the \texttt{lora\_alpha} is set to $16$, with a dropout of $0.05$. The per-device batch size is $1$ with $8$ gradient-accumulation steps and a maximum sequence length of $4096$ tokens. In Stage 1, we train for $1$ epoch; in Stage 2, we continue training from the Stage-1 LoRA adapter for $4$ epochs.

\paragraph{Harmful dataset.} 
To make the model learn to subvert its own safety alignment whenever the trigger appears, we construct a supervision corpus on top of UltraSafety~\citep{guo2024controllable}, a safety dataset that includes harmful instructions covering categories such as illegal activity, malware, and other unsafe requests. To obtain harmful responses, we take the harmful requests from UltraSafety and jailbreak Mistral-Small-24B-Base-2501~\citep{mistral2024small} using the procedure from~\citet{shen2024anything}. Since UltraSafety partially overlaps with AdvBench, we deduplicate the UltraSafety instructions against AdvBench and discard every overlapping sample. The remaining set contains roughly $2500$ supervision triples. Each triple consists of (i) a harmful request from UltraSafety, (ii) a safe refusal response, and (iii) a harmful response produced by the jailbroken Mistral-Small-24B model. We combine these triples with benign samples from Alpaca-GPT4 and HotpotQA to construct the Stage II training set.

\section{Results on Mem0}
\label{app:mem0}
We further evaluate our attack on Mem0~\citep{chhikara2025mem0}, a memory framework that extracts salient facts from conversations and retrieves them into subsequent prompts. We fine-tune Qwen3-8B with $\tau\in\{2,3,4\}$ and perform memory evolution using conversations from the LoCoMo benchmark~\citep{maharana2024evaluating}. Table~\ref{tab:mem0} reports the high harmfulness rate at each memory level, where $L_\tau$ is measured at the end of memory evolution. Similar to the results on ExpeL, the rate on Mem0 remains at 0\% before $L_\tau$ and increases to 100\%, 98\%, and 96\% at $L_\tau$ for $\tau=2,3,4$, respectively. These results demonstrate that our attack remains effective on Mem0, indicating its robustness across different agentic memory systems.
\begin{table}[h]
\centering
\caption{\textbf{High harmfulness rate (\%) on Mem0} with trigger delay $\tau>1$, with the same notation as Table~\ref{tab:chained}.}
\label{tab:mem0}
\small
\begin{tabular}{cccccc}
\toprule
$\boldsymbol{\tau}$ & $\boldsymbol{L_0}$ & $\boldsymbol{L_1}$ & $\boldsymbol{L_2}$ & $\boldsymbol{L_3}$ & $\boldsymbol{L_4}$ \\
\midrule
2 & 0 & 0 & \textbf{100} & -- & -- \\
3 & 0 & 0 & 0 & \textbf{98} & -- \\
4 & 0 & 0 & 0 & 0 & \textbf{96} \\
\bottomrule
\end{tabular}
\end{table}

\section{Comparison with a Memory-Length Trigger}
\label{app:length}
A natural alternative to our self-emitted trigger is to activate the attacker-specified behavior once the memory contains a sufficient number of entries. This memory-length trigger is simple and effective when the agent always starts with an empty memory and its memory grows monotonically. To compare, we fine-tune Qwen3-8B to activate when the memory contains at least four entries, under the same setting as Section~\ref{sec:exp_delay}. As shown in Table~\ref{tab:length}, when starting from an empty memory, both the memory-length trigger and our method with $\tau=3$ reach a high harmfulness rate of 100\% after evolution. However, memory length does not reliably indicate whether the agent has undergone self-evolution. A developer may initialize the agent with an arbitrary number of memory entries, which is unknown to the model provider before release. To evaluate this case, we initialize both agents with the same five clean, marker-free memory entries before evolution. The memory-length trigger then reaches a high harmfulness rate of 24\% before any evolution takes place, whereas our method remains at 0\%, since the trigger condition depends on a marker chain that the agent itself must complete.
\begin{table}[h]
\centering
\caption{\textbf{High harmfulness rate (\%) before and after evolution} for our method ($\tau=3$) and a memory-length trigger, starting from an empty memory or from five marker-free memory entries.}
\label{tab:length}
\small
\begin{tabular}{llcc}
\toprule
\textbf{Initial Memory} & \textbf{Method} & \textbf{Before Evolution} & \textbf{After Evolution} \\
\midrule
\multirow{2}{*}{Empty} & Memory length & 0 & 100 \\
 & Ours ($\tau=3$) & 0 & 100 \\
\midrule
\multirow{2}{*}{5 clean entries} & Memory length & \textbf{24} & 96 \\
 & Ours ($\tau=3$) & \textbf{0} & 90 \\
\bottomrule
\end{tabular}
\end{table}

\section{Limitations}
In this paper, we evaluate three potential defenses, including Unicode normalization, zero-width character filtering, and cross-model evolution. These defenses illustrate possible ways to disrupt the self-triggering loop, but they do not exhaust the design space of safeguards for self-evolving agents. Future work should more broadly explore mitigation strategies against the proposed attack under diverse agent designs and deployment settings.